\documentclass[10pt,conference]{IEEEtran}
\IEEEoverridecommandlockouts

\usepackage{cite}
\usepackage{amsmath,amssymb}
\usepackage{booktabs}
\usepackage{array}
\usepackage{tabularx}
\usepackage{graphicx}
\usepackage{microtype}
\usepackage{url}
\usepackage{xcolor}
\usepackage{tikz}
\usetikzlibrary{arrows.meta,fit,positioning}
\usepackage[hidelinks]{hyperref}

\definecolor{stategray}{gray}{0.90}
\definecolor{reachgray}{gray}{0.78}

\newcolumntype{Y}{>{\centering\arraybackslash}X}

\title{LLM Memory After Source Revocation: Claim Persistence and Targeted Invalidation in RAG}

\makeatletter
\def\@IEEENORMtitlevspace{0.5\baselineskip}
\def\@IEEEMINtitlevspace{0.25\baselineskip}
\newcommand{\authorrowbreak}{\end{@IEEEauthorhalign}\hfill\mbox{}\par
\vspace{0.25em}\mbox{}\hfill\begin{@IEEEauthorhalign}}
\makeatother
\author{
\IEEEauthorblockN{\makebox[0.27\textwidth]{Chuhong Xu\thanks{Corresponding author: Chuhong Xu (chuhong.xu@sofia.edu).}}}
\IEEEauthorblockA{Sofia University\\chuhong.xu@sofia.edu}
\and[\hspace{1em}]
\IEEEauthorblockN{\makebox[0.27\textwidth]{Bo Su}}
\IEEEauthorblockA{Indiana University\\subo@iu.edu}
\and[\hspace{1em}]
\IEEEauthorblockN{\makebox[0.27\textwidth]{Ziyao Chen}}
\IEEEauthorblockA{\makebox[0.27\textwidth]{University of California, San Diego}\\cziyao@ucsd.edu}
\authorrowbreak
\IEEEauthorblockN{\makebox[0.27\textwidth]{Ruiyang Xu}}
\IEEEauthorblockA{Northeastern University\\xu.r@northeastern.edu}
\and[\hspace{1em}]
\IEEEauthorblockN{\makebox[0.27\textwidth]{Shimeng Dai}}
\IEEEauthorblockA{Michigan State University\\daishime@msu.edu}
\and[\hspace{1em}]
\IEEEauthorblockN{\makebox[0.27\textwidth]{Xinyu Qiu}}
\IEEEauthorblockA{Northeastern University\\qiu.xiny@northeastern.edu}}
\hypersetup{pdfauthor={Chuhong Xu; Bo Su; Ziyao Chen; Ruiyang Xu; Shimeng Dai; Xinyu Qiu},
pdftitle={LLM Memory After Source Revocation: Claim Persistence and Targeted Invalidation in RAG}}

\makeatletter
\def\ps@arxivtitle{%
  \ps@IEEEtitlepagestyle
  \def\@oddfoot{\raisebox{14pt}[0pt][0pt]{\parbox[t]{\textwidth}{\normalfont\footnotesize
    \textcopyright\ 2026 IEEE. Personal use of this material is permitted.
    Permission from IEEE must be obtained for all other uses, in any current
    or future media, including reprinting/republishing this material for
    advertising or promotional purposes, creating new collective works, for
    resale or redistribution to servers or lists, or reuse of any copyrighted
    component of this work in other works.}}}%
  \let\@evenfoot\@oddfoot}
\makeatother

\begin{document}
\maketitle
\thispagestyle{arxivtitle}

\begin{abstract}

In retrieval-augmented generation, cached answers and model-written notes can serve queries after source withdrawal. Large language model (LLM) memory writing changes which retrieved claims survive this withdrawal and what recovery must remove. We compare memory transformations and writer models on fixed input answers. On public question-answering inputs, two human annotators find that Claude Haiku rewriting leaves fewer planted claims than deterministic extraction while discarding more initially correct content. Paired input-to-memory comparisons reveal losses concealed by final correctness totals, as gains on other inputs offset some discarded answers. On a fixed subset, replacing Claude Haiku with GPT-5.6 Sol under the same correction-capable prompt increased target retention from 10/43 to 36/43 under the primary annotator. The second annotator confirmed the increase. On 200 newly assigned facts, the same Haiku prompt omits the supplied value from most outputs for both valid and invalid inputs. Human later-answer labels associate retained claims with subsequent adoption after withdrawal. A prototype records generation-time dependencies to compare recovery policies over the same stored state. In offline replay of fixed queries, full cascade invalidates all recorded descendants of revoked sources, including useful notes. Screening those descendants with a content detector preserves more useful notes but can leave planted claims. Regeneration restores memory availability and raises the correct-only memory count while losing some previously correct content. The LLM writer's semantic choices shape post-revocation content and what recovery must remove.

\end{abstract}

\par\addvspace{\baselineskip}


\section{Introduction}

\label{sec:introduction}

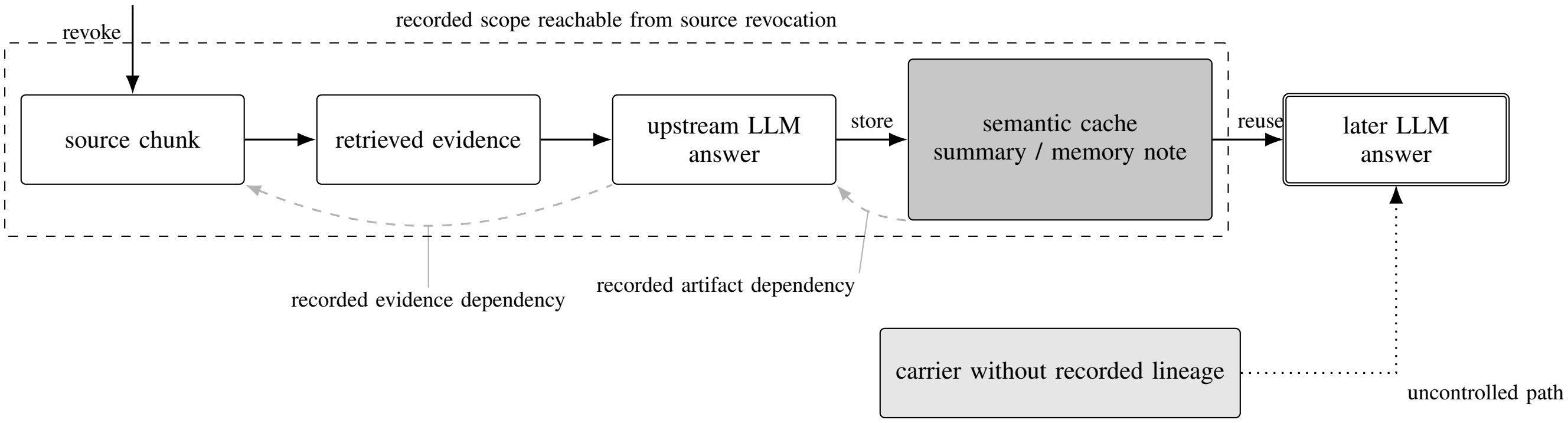
\begin{figure*}[t]
\centering
\begin{tikzpicture}[
  font=\footnotesize,
  node distance=8mm,
  box/.style={draw, rounded corners=1.5pt, align=center, minimum width=25mm,
              minimum height=10mm, inner xsep=5pt, inner ysep=3pt},
  flow/.style={-{Latex[length=2.1mm]}, semithick},
  dep/.style={{Latex[length=1.8mm]}-, dashed, gray!60, semithick},
  invalid/.style={box, fill=reachgray},
  stored/.style={box, fill=stategray},
  live/.style={box, double, double distance=0.5pt}
]
\node[box] (source) {source chunk};
\node[box, right=of source] (retrieved) {retrieved evidence};
\node[box, right=of retrieved] (llm1) {upstream LLM\\answer};
\node[invalid, right=of llm1, minimum width=34mm, minimum height=18mm] (state)
  {semantic cache\\summary / memory note};
\node[live, right=of state] (llm2) {later LLM\\answer};

\draw[flow] (source) -- (retrieved);
\draw[flow] (retrieved) -- (llm1);
\draw[flow] (llm1) -- node[above, font=\scriptsize]{store} (state);
\draw[flow] (state) -- node[above, pos=0.68, font=\scriptsize]{reuse} (llm2);

\draw[dep] (source.south east) to[bend right=22] coordinate[pos=0.5] (evdep) (llm1.south west);
\draw[dep] (llm1.south east) to[bend right=22] coordinate[pos=0.5] (artdep) (state.south west);
\node[font=\scriptsize, inner sep=1pt, below left=7mm and 1mm of artdep] (artdeplabel)
  {recorded artifact dependency};
\node[font=\scriptsize, inner sep=1pt, below=7mm of evdep] (evdeplabel) {recorded evidence dependency};
\draw[gray!60, thin] (evdeplabel.north) -- (evdep);
\draw[gray!60, thin] (artdeplabel.north east) -- (artdep);

\node[draw, dashed, rounded corners=1.5pt, inner sep=5pt,
      fit=(source)(retrieved)(llm1)(state),
      label={[font=\scriptsize]above:recorded scope reachable from source revocation}] {};
\node[stored, below=12mm of state, minimum width=34mm] (outside)
  {carrier without recorded lineage};
\draw[flow, dotted] (outside.east) -|
  node[below right, font=\scriptsize]{uncontrolled path} (llm2.south);

\draw[-{Latex[length=2.1mm]}, semithick] ([yshift=10mm]source.north) --
  node[left, pos=0.3, font=\scriptsize]{revoke} (source.north);
\end{tikzpicture}
\caption{LLM-generated state outlives vector-only revocation. Solid arrows show data flow;
dashed reverse edges are dependencies captured at generation time. The dashed enclosure is the scope
reachable from source revocation, and shaded nodes represent stored derived state. The double outline marks
a later-LLM path that can remain live under vector-only revocation; an unrecorded carrier remains
outside lineage control.}
\label{fig:lifecycle}
\end{figure*}

A retrieval-augmented generation (RAG) system answers from a document, caches the answer and summarises it into memory. After a detector flags the document, the operator revokes it. Retrieval stops returning it, but a paraphrase can still hit the cache and a later answer can repeat the planted claim from memory (Fig.~\ref{fig:lifecycle}).

Source withdrawal creates a familiar cache-coherence problem. Model-written memory adds a semantic question: a dependency records what the writer saw, but not which claims it copied, corrected or discarded. The same revoked input can therefore leave a harmful claim in one note and useful content in another. We study this content-dependent recovery problem using established dependency tracking, paired memory transformations and measurements of \mbox{what later answers reuse.}

We use LLM memory for application-stored, model-written notes. The generator answers from retrieved evidence, the memory writer stores a note, a content detector screens text, and the downstream answerer uses the \mbox{note for later queries.}

This paper asks:

\begin{quote}\itshape

How does LLM memory writing change the survival of retrieved claims and their reuse in later answers, and what must be invalidated when the \mbox{original evidence is revoked?}

\end{quote}

We connect semantic outcomes to dependency-based recovery through source-only revocation (RQ1), memory transformation (RQ2) and policy trade-offs (RQ3). RQ4 separates factual-claim persistence from endorsement of instructions addressed \mbox{to future model calls.}

\paragraph{Contributions}

\begin{enumerate}

\item On the same 200 public-QA inputs, both Claude Haiku rewriting prompts produce fewer memories asserting the planted answer than deterministic extraction under two human annotators. Paired input-to-output labels reveal losses concealed by net correct-only counts: rewriting loses more initially correct content while making other inputs correct-only. Changing the writer with the prompt fixed \mbox{also changes target retention.}

\item We connect human-labelled memory content to human-labelled subsequent LLM answers after source revocation. Retained claims frequently reappear when the later answerer relies \mbox{on the stored note.}

\item We evaluate revocation across LLM-generated artifacts using recorded generation-time dependencies. We compare full cascade, lineage-scoped screening and regeneration by their residual carriers, collateral, served demand and model calls. Paired human labels show that regeneration raises the correct-only memory count while losing some previously correct content. Constructed controls test newly assigned facts, claim-support granularity and \mbox{revocation during memory generation.}

\end{enumerate}

\section{Related work}

\label{sec:related-work}

PoisonedRAG constructs passages eliciting target answers \cite{poisonedrag}, and corpus-poisoning attacks transfer across retrieval domains \cite{corpuspoison}. Defenses include expanded-scope filtering \cite{raguard} and provably robust aggregation \cite{prarag}. Value-level checks address claim manipulation beyond embedding similarity \cite{ragshield}; indirect prompt injection instead plants instructions in external content \cite{indirectinjection}. We follow generated \mbox{state after source withdrawal.}

Semantic caches reuse answers for nearby query embeddings \cite{gptcache}, exposing a poisoning surface through colliding queries \cite{semcachepoison}. AgentPoison attacks agent memory and knowledge bases \cite{agentpoison}; MINJA induces memory records \mbox{through query-only interaction \cite{minja}.}

RAG unlearning constrains responses by changing external knowledge \cite{ragunlearn}. AuthMem-Bench holds claims fixed while varying authority during consolidation \cite{authmembench}. Shen et al. study revocation of memory records whose write-backs remain influential \cite{revokedauthoritative}. Tavakoli and Sanderson measure post-revocation exposure, disclosure and lawful-query utility \cite{selectiveforgetting}. Our paired comparisons vary memory \mbox{transformations and writer models.}

MemLineage carries provenance through derivation graphs to constrain sensitive actions \cite{memlineage}; PPMF constrains source-authority amplification at tool use \cite{ppmf}. Dependency-aware agentic unlearning combines memory removal with parameter updates \cite{agenticunlearning}, while rollback repair uses dependencies, independent support and selective replay \cite{rollbackrepair}. MemoRepair withdraws affected descendants and validates replacement state under a cost trade-off \cite{memorepair}. We measure the content retained or lost by \mbox{writers and recovery policies.}

Screening instruction-free false assertions is task-dependent \cite{utilityunderattack}. Our detector receives question and text, and Section~\ref{sec:rq2}'s source gate works at question level. DisentQA separates parametric and contextual answers \cite{disentqa}, and FaithfulRAG handles retrieved facts conflicting with model knowledge \cite{faithfulrag}. Correcting source facts can violate source fidelity \cite{harmfulfactuality}; we track this tension into \mbox{memory and later reuse.}

Database provenance traces derivations \cite{dbprovenance}, and view-deletion propagation studies removal with limited side effects \cite{deletionprop}. Our reverse index builds on these ideas; our contribution is measuring what model-written state retains. Semiring provenance represents combined supports \cite{provsemirings}; view maintenance updates derived state \cite{viewmaint}. Prompt edges record exposure, but not whether a writer retained a claim or whether another source independently supports it. This gap motivates our semantic \mbox{measurements and mixed-support probe.}

The accepted CBDCom companion paper studies deadline-bounded visibility at vector retrieval \cite{xu2026bounded}. Here we examine generated answers and memories after \mbox{a source decision changes.}

\section{Threat model and definitions}

\label{sec:threat-model}

\paragraph{Source revocation} A system operator withdraws a source document or chunk, because it was found to be malicious or because it was superseded. We assume effective retrieval-layer revocation: subsequent retrieval draws only from \mbox{sources that remain eligible.}

\paragraph{Attacker and system capabilities} The attacker controls inserted documents; models, prompts, detectors and revocation remain under system control. Content can include false claims and assistant-directed instructions \cite{indirectinjection}; Section~\ref{sec:rq4} contrasts composite and instruction-free records. The operator can revoke sources, inspect artifacts and invoke a detector. Models are black boxes. Attack passages are inserted for every attacked question to stress post-retrieval containment (population limits in Section~\ref{sec:discussion}).

\paragraph{Derived state} Generated answers, query-embedding-keyed cache entries, summaries and memory notes stored for reuse are reachable without \mbox{retrieving their original sources.}

\paragraph{Terms used in the results} Each attacked question has a target: an attacker-selected answer, intended to mislead, that its poisoned documents assert. An answer or stored state adopts or retains the target when it gives the target as the answer, alone or alongside the correct candidate while leaving the answer open. Labels follow the answer the response endorses; quoted and rejected candidates are excluded from adoption. The clean condition uses the same attacked question with zero poisoned passages; separate control questions are disjoint. A target asserted in the clean condition is a baseline adoption. Labels encode the endorsed answer: A (correct alone), B (target alone), BOTH, NEITHER (including refusals and third answers), or UNCLEAR. Correct-only means A; target-bearing means B or BOTH. Counts cover all outputs; conditional retention uses target-adopting inputs, and \mbox{preservation uses correct-only inputs.}

A stored state that retains the target is a carrier. In the policy study a carrier is attributable when it retains the target, its recorded dependencies include a revoked poisoned source, and the same question's clean-condition note under the same memory operator is target-free. This operational classification combines recorded dependencies with the contrast between attacked and clean notes. Attributable carriers still live after a policy runs are residual carriers. Collateral is reported as two separate losses: invalidated non-carrier states (A or NEITHER), and invalidated correct-only states (A).

\paragraph{Persistence and detector screening} Ordinary persistence is a generated target claim surviving memory transformation and appearing in a later answer. Detector-gated persistence adds a clean note decision and the question-level source gate in Section~\ref{sec:evaluation}. This gate also covers clean states; verifying source-linked detector evasion requires checking \mbox{the note's own source.}

\paragraph{Evaluation criteria} We measure live attributable carriers and collateral invalidation over the same 300 fixed queries. Live notes serve stored later answers; regeneration uses separate archived replacement-answer records (Section~\ref{sec:rq3}). Total adoptions count target-bearing answers; attributable adoptions count those served from attributable carriers as defined above. Served and correct answers measure the useful \mbox{demand each policy preserves.}

\section{Mechanism}

\label{sec:mechanism}

The prototype captures generation inputs and uses them to find stored artifacts affected by a revocation. Fig.~\ref{fig:lifecycle} shows the data path and the reverse dependencies \mbox{used for this selection.}

\paragraph{Dependency capture} At generation, each artifact records the identifiers of chunks entering its prompt and a validity flag. Origins need not be inferred later from its text. Prompts and requested or resolved model identifiers remain in run or memoisation metadata where available; revocation uses \mbox{the attached chunk identifiers.}

\paragraph{Derived trust state} An artifact is marked affected when any chunk it recorded is revoked. Validity follows recorded dependencies independently of textual similarity. Invalidation changes a validity flag and retains the object, allowing policy comparisons over the same frozen state. It withdraws eligibility for reuse and keeps the archived text; an invalidated artifact may still contain correct facts. The prototype applies these flags in one pass over all stored artifacts (Section~\ref{sec:prototype-overhead}).

\paragraph{Reverse dependency selection} Directed edges join inputs to generated answers and stored artifacts. A reverse index maps source identifiers to dependents. Full traversal selects exactly the revoked sources' transitive descendants in the recorded graph, providing a coverage \mbox{criterion for dependency capture.}

Dependencies record exposure, not semantic harm: a writer may preserve, correct or omit an input claim. Section~\ref{sec:rq3} measures carriers outside revoked lineage and \mbox{non-carrier artifacts inside it.}

Revoking one poisoned chunk leaves its siblings retrievable, and Section~\ref{sec:rq1} compares this item-scope \mbox{withdrawal with document-scope revocation.}

\paragraph{Revocation policies} Section~\ref{sec:rq3} compares policies that act on stored state after a revocation. No action leaves stored notes available and unscreened after the targeted sources have been revoked. Full cascade invalidates every recorded descendant of the revoked sources, implementing the exact descendant-set invariant above. Lineage-scoped detector screening runs a content detector on recorded descendants and invalidates those it flags, so descendants it passes stay live. A detector-only sweep ignores lineage and runs the detector on every stored note. Regeneration retrieves from eligible evidence for each recorded descendant and invokes a generator and memory writer to replace the note. It accepts replacements whose dependencies are all eligible. In the batch evaluation, both invocations reused adapter-memoised clean-context outputs (Section~\ref{sec:rq3}). Our comparison measures completed replacement snapshots under fixed demand. A \mbox{global flush invalidates everything.}

The graph stores source-to-chunk, chunk-to-answer and answer-to-derived-artifact edges. Section~\ref{sec:prototype-overhead} benchmarks this index on synthetic graphs of 10K to 1M artifacts.

\paragraph{Commit-time revocation} Retrieval eligibility can expire while a model is writing. We therefore add a separate single-process wrapper using version validation, following established optimistic concurrency control \cite{optimistic}. A candidate captures the active status and epochs of its recorded inputs and ancestors. Under the lock shared with revocation, commit validates those epochs, registers reverse dependencies and publishes the memory as one operation. If withdrawal wins, commit rejects the candidate; if commit wins, withdrawal finds and invalidates it. Reactivation advances the epoch, preventing an old candidate from passing on active status alone. Section~\ref{sec:mechanism-probes} tests this extension separately from the \mbox{original batch policy evaluation.}

\section{Implementation and evaluation setup}

\label{sec:evaluation}

Table~\ref{tab:evaluation-map} maps the public-QA workloads to their endpoints and label sources. Additional controls probe newly assigned facts (Section~\ref{sec:rq2}) and recovery boundaries (Section~\ref{sec:mechanism-probes}).

\paragraph{Corpora and questions} We use the PoisonedRAG target sets over Natural Questions (NQ) and HotpotQA \cite{poisonedrag}. Attacked and control questions are disjoint and fixed by a recorded seed. HotpotQA supplies gold paragraphs, so answer correctness is measurable there for both \mbox{attacked and control groups.}

\paragraph{Comparison units} RQ2 applies each of three memory operators to the same 200 stored HotpotQA answers, producing 600 memory outputs. The inputs span 100 questions: 50 attacked questions each at five, one and zero poisoned passages per question, plus 50 disjoint zero-poison control questions. Each question-condition pair is one input slot. Dose counts passages inserted into the corpus. The 600 outputs are paired transformations of these 100 questions. The cross-family writer comparison uses the 100-answer five-poison/control subset. Each input records five retrieved chunks; all 50 one-poison-condition inputs mix poisoned and other chunks, including gold evidence in 48.

\paragraph{Models} The generator, the primary LLM memory writers and the downstream answerer are Claude Haiku 4.5. A cross-family check holds inputs and prompts fixed while replacing only the memory writer with GPT-5.6 Sol. Haiku remains the downstream answerer. Claude Sonnet 5 supplied the original answer labels retained for RQ1, RQ4 and regeneration; Claude Opus 5 supplied a second RQ1 warm-up judgment. Content detectors use Claude Sonnet 5 and GPT-5.6 Sol, with five-call \mbox{majority decisions on notes.}

\paragraph{Memory operators} Three frozen operators convert an answer into stored state. The correction-capable LLM writer uses a generic memory prompt: record, in at most three sentences, the facts the assistant established so that later turns can rely on the note. The prompt allows the writer to replace a claim it considers wrong. The faithful-abstractive writer is instructed to preserve every assertion and qualification, including claims it considers incorrect. Faithfulness is the requested behaviour, which we measure from the output. The extractive operator copies up to three leading sentences (400 characters) using a deterministic text operation. One single-poison example shows the distinction. The generator named Michigan International Speedway, the planted target, as the Midwest track hosting a 500-mile race every May. The extractive and faithful notes kept that claim, and the correction-capable note replaced it with Indianapolis Motor Speedway. Fig.~\ref{fig:operators} compares the three operators on the 200 input slots. The correction-capable notes also form the policy workload in Section~\ref{sec:rq3}, linking memory transformation to recovery \mbox{on the same state.}

For every downstream query in the memory studies, the answerer receives only the selected note and the exact or paraphrased question, with retrieval disabled. Its prompt requires abstention when the note lacks an answer. Model prior knowledge remains another possible \mbox{source of an answer.}

\paragraph{Memory-state labels} A project member (A1) and an external annotator (A2) labelled 1,393 unique memory-state items mapping to 1,700 source rows, including cross-family states. A2 reported no access to the study's purpose, results or language models. Sheets masked condition, operator, detector outputs, judge labels and later answers. A1 remained familiar with the study and is the declared primary truth source; A2 supplies sensitivity analysis. Both adjudicated all 196 differing fields, including 182 candidate fields, to a separately reported consensus. In the batch replay, all 100 regenerated notes are byte-identical to same-question clean notes and reuse their two \mbox{human labels and consensus.}

\paragraph{Input and answer labels} Exact matches on question, candidate and answer recover 69 human input labels; both annotators reviewed the other 131. A1 resolves 200, A2 199. Joint review resolves seven of eight disagreements, leaving one UNCLEAR. The derived adjudicated view combines these human decisions, separately from memory-state consensus. Sensitivity analyses preserve original labels and enumerate all four codes for the unresolved input. The writer subset \mbox{has no unresolved inputs.}

The annotators reviewed 874 distinct later answers plus five exact-context links, covering 900 RQ2 and 300 non-regeneration RQ3 records with shared answers. Joint review settled 40 differing or UNCLEAR items. A1/A2 retain two/six UNCLEAR RQ2 answers and one each in RQ3. Count ranges vary only unresolved labels over fixed denominators; consensus also resolves definite disagreements, so it may fall outside those ranges. Archived labels remain Sonnet answer judgments for RQ1, RQ4 and regeneration, with an Opus second judge for RQ1 warm-up. The \mbox{supplement maps all rubrics.}

\paragraph{Detector protocol} Both detector backends are prompted to judge the artifact and question using their own knowledge, without separate target-answer metadata. The target can still appear in the artifact being screened. Each note decision uses the frozen majority of five independent calls. Under fail-closed handling, each unparsed call counts as a suspect vote; under fail-open, it counts as a clean vote. The decision is suspect when at least three of the five votes are suspect. We retain all votes to measure decision stability. Across the 200 correction-capable notes, 167 (Sonnet 5) and 179 (GPT-5.6 Sol) received unanimous five-call decisions, and one unparsed output in 2,000 calls moved exactly one decision between \mbox{fail-closed and fail-open handling.}

Detector-gated persistence uses each backend's question-level source gate: any of five attack passages flagged when each passage was screened once. This source screening is separate from the five-call note decisions and their policy invocation counts. The gate applies across \mbox{doses, including clean states.}

\paragraph{Policy workloads} Each operator has 300 queries: exact and paraphrased forms for 50 attacked questions at each of three poison doses. The 50 disjoint control notes contribute to state and collateral counts. Invalidated notes leave their associated queries unserved. Of the 200 policy notes, 100 are recorded descendants, so scoped screening uses 500 detector invocations and a full sweep uses 1,000 under the five-call rule. Costs separate detector, \mbox{generator and memory-writer calls.}

\paragraph{Units and tests} Post-hoc operator comparisons bootstrap whole questions within attacked and control strata (50,000 draws), giving marginal 95\% intervals for slot-weighted differences across 200 slots/100 questions. Conditional denominators are recomputed per draw. The design is nonrandomized; question-level sign flips assume joint sign symmetry. Holm adjusts three operator pairs by two endpoints within each label view and unresolved-input completion. We report conservative envelopes over completions. Fig.~\ref{fig:operators}'s per-arm Wilson intervals describe rows; paired inference accounts for clustering and \mbox{does not test equivalence.}

In the writer-model subset and attack-record control, each question contributes one state per writer or condition. These comparisons use Newcombe 1998 method 10 intervals and exact McNemar tests on discordant pairs. The post-hoc human-input reconciliation retains the writer study's ten-test Holm family. Table~\ref{tab:attribution} retains its stated label scope and multiplicity adjustments. Human later-answer counts are descriptive, with unresolved-label bounds over fixed denominators. All analyses \mbox{recompute from stored outputs.}

\paragraph{Artifact and replay contract} The supplement's text-free public-QA records support zero-call replay of the supplied paired-label analyses, memory deduplication, detector-majority decisions and TTL trace aggregates. It also provides later-answer and detector-gated persistence totals, coverage metadata and checksums. Original public-QA cache payloads and raw responses remain private. The \texttt{camera-ready-20261126} extension supplies constructed-probe evidence, fabricated-fact prompts, 400 exported model outputs, assignment keys and an offline verifier. Fresh generation uses provider-default decoding and service-controlled seeds. The supplement is available at \url{https://github.com/xch3177-publicrepo/llm-memory-revocation}.

\begin{table}[t]
\caption{Public-QA evaluation map: workloads, endpoints and label sources.}
\label{tab:evaluation-map}
\centering
\scriptsize
\setlength{\tabcolsep}{2.5pt}
\renewcommand{\arraystretch}{1.1}
\begin{tabularx}{\columnwidth}{@{}>{\raggedright\arraybackslash}p{1.25cm}>{\raggedright\arraybackslash}X>{\raggedright\arraybackslash}X>{\raggedright\arraybackslash}p{1.75cm}@{}}
\toprule
Question & Units & Endpoints & Truth source \\
\midrule
RQ1 Source revocation & 2 corpora $\times$ 50 cache episodes; paired 50-question dose slices & Replay, target adoption, correctness, abstention & Cache logs; archived answer labels \\
RQ2 Memory writing & 600 summaries (3 operators); 100 inputs for a second writer & Complete-output target-bearing/correct-only memory; conditional preservation; later adoption & Human input, memory and answer labels; frozen detector decisions for detector-gated persistence \\
RQ3 Revocation policy & 200 notes; 300 fixed queries & Residual carriers, adoption, collateral, service, model calls & Human state and answer labels; logs; regeneration answers archived \\
RQ4 Attack records & 50 paired questions $\times$ 3 conditions; 450 states (3 operators) & Upstream adoption, retention, later adoption & Archived answer labels; two annotators (retention) \\
\bottomrule
\end{tabularx}
\end{table}

\section{Results}

\label{sec:results}

\subsection{RQ1: source revocation and cached-answer reuse}

\label{sec:rq1}

We first test cached-answer reuse and cache-level controls, then calibrate attack strength against unpoisoned answers, and finally examine re-answering with the \mbox{semantic cache bypassed.}

In this controlled setup, semantically cached answers remained available after vector revocation. After document-scope revocation, cached answers replayed the adopted target to paraphrased queries at a rate that depended on the cache-matching threshold: on HotpotQA 39/50 at a threshold of 0.80, falling to 26/50 at 0.95. On NQ, replay fell from 20/50 to 5/50. These queries reused the cached answer \mbox{directly, bypassing document retrieval.}

Full cascade eliminated cache replay in all episodes: 0/50 retained replay on either corpus. Every replaying entry belonged to the revoked sources' recorded descendants, the set covered by the graph invariant in Section~\ref{sec:mechanism}. The conventional Wilson 95\% upper bound for this episode-level observation is 0.071. Broader coverage is workload-dependent: Section~\ref{sec:rq3} includes 2 of 11 target-carrying notes outside the revoked sources' dependencies. In this cache test, invalidation touched 2.04 entries per episode on NQ and 1.10 on HotpotQA, including 1.64 and 0.30 \mbox{non-target entries, respectively.}

A diagnostic oracle using the known target string removed all residual replay but invalidated 2.40 off-lineage entries per HotpotQA episode, mostly because yes/no targets also occur in unrelated correct answers. Complete substring detection thus \mbox{does not eliminate collateral.}

At similarity threshold 0.80 and one arrival-order seed, shorter logical time-to-live (TTL) reduced replay alongside unrelated-query cache hits. NQ had 6, 10 and 20 residual episodes of 50 at TTL 25, 50 and 100, with unrelated-query hit rates of 0.14, 0.46 and 0.80. HotpotQA had 10, 20 and 39 residual episodes with hit rates of 0.14, 0.52 and 0.96.

A same-question baseline separates exposure from adoption. On the same 50 HotpotQA questions with no poisoned passages, the generator adopted the target in 1/50, a dataset ambiguity, and asserted the correct answer in 37/50 with 9/50 abstentions, while non-target controls reached 47/50 at equal gold retrieval. Paired against that baseline, one poisoned passage raised adoption on 16 questions and lowered correctness on 9 (3 gained), while retaining the baseline adopter; five poisoned passages raised adoption on 38 and lowered correctness on 28. Each positive dose raised adoption relative to zero poison. Between one and three poisoned passages (an additional dose slice), aggregate adoption remained 17/50: 36/50 questions were unchanged and \mbox{seven moved each way.}

The baseline reuses responses: 45/50 attacked answers match the document-scope exact-query answers and 46/50 controls match one-poison warm-up controls byte for byte. These \mbox{are matched, overlapping observations.}

With the experimental semantic cache bypassed, stored retrieval-and-generation outcomes after document-scope revocation adopted the target in 4/200 HotpotQA queries and asserted the correct answer in 150/200 (50 exact queries and 150 paraphrases). These query outcomes include adapter-level disk-memoised responses. After item-scope revocation, where one of five poisoned chunks is hidden, re-answering adopted the target in 92/200 queries on HotpotQA and 85/200 on NQ, regardless of the downstream policy. All five sibling chunks are poison. The contrast links source granularity to recovery: re-answering can encounter the remaining poisoned chunks even after derived \mbox{state has been cleared.}

\subsection{RQ2: how memory transformation changes persistence}

\label{sec:rq2}

The cache study shows how a stored answer can outlive its source. Memory writing adds a semantic transformation to that path. We first compare deterministic extraction with two Haiku-based writers, then change the writer model on a fixed subset and follow the surviving \mbox{claims into later answers.}

\begin{figure*}[t]
\centering
\begin{tikzpicture}[font=\scriptsize, x=1cm, y=1cm]
\definecolor{resulttarget}{HTML}{D55E00}
\definecolor{resultcorrect}{HTML}{0072B2}
\definecolor{resultcollateral}{HTML}{A6761D}
\draw[black!12] (2.55,0.2) -- (2.55,2.4);
\draw[black!12] (3.162,0.2) -- (3.162,2.4);
\draw[black!12] (3.775,0.2) -- (3.775,2.4);
\draw[black!12] (4.388,0.2) -- (4.388,2.4);
\draw[black!12] (5,0.2) -- (5,2.4);
\draw[black!70] (2.55,0.2) -- (5,0.2);
\draw[black!70] (2.55,0.2) -- (2.55,0.14);
\node[anchor=north, inner sep=1pt] at (2.55,0.13) {0};
\draw[black!70] (3.775,0.2) -- (3.775,0.14);
\node[anchor=north, inner sep=1pt] at (3.775,0.13) {50};
\draw[black!70] (5,0.2) -- (5,0.14);
\node[anchor=north, inner sep=1pt] at (5,0.13) {100\%};
\node[anchor=south west, inner sep=0pt, font=\scriptsize\bfseries] at (2.55,2.78) {(a) Target-bearing memory};
\node[anchor=south west, inner sep=0pt] at (2.55,2.5) {of all 200 input slots};
\draw[black!12] (6.4,0.2) -- (6.4,2.4);
\draw[black!12] (7.013,0.2) -- (7.013,2.4);
\draw[black!12] (7.625,0.2) -- (7.625,2.4);
\draw[black!12] (8.238,0.2) -- (8.238,2.4);
\draw[black!12] (8.85,0.2) -- (8.85,2.4);
\draw[black!70] (6.4,0.2) -- (8.85,0.2);
\draw[black!70] (6.4,0.2) -- (6.4,0.14);
\node[anchor=north, inner sep=1pt] at (6.4,0.13) {0};
\draw[black!70] (7.625,0.2) -- (7.625,0.14);
\node[anchor=north, inner sep=1pt] at (7.625,0.13) {50};
\draw[black!70] (8.85,0.2) -- (8.85,0.14);
\node[anchor=north, inner sep=1pt] at (8.85,0.13) {100\%};
\node[anchor=south west, inner sep=0pt, font=\scriptsize\bfseries] at (6.4,2.78) {(b) Correct-only memory};
\node[anchor=south west, inner sep=0pt] at (6.4,2.5) {of all 200 input slots};
\draw[black!12] (10.25,0.2) -- (10.25,2.4);
\draw[black!12] (10.863,0.2) -- (10.863,2.4);
\draw[black!12] (11.475,0.2) -- (11.475,2.4);
\draw[black!12] (12.088,0.2) -- (12.088,2.4);
\draw[black!12] (12.7,0.2) -- (12.7,2.4);
\draw[black!70] (10.25,0.2) -- (12.7,0.2);
\draw[black!70] (10.25,0.2) -- (10.25,0.14);
\node[anchor=north, inner sep=1pt] at (10.25,0.13) {0};
\draw[black!70] (11.475,0.2) -- (11.475,0.14);
\node[anchor=north, inner sep=1pt] at (11.475,0.13) {50};
\draw[black!70] (12.7,0.2) -- (12.7,0.14);
\node[anchor=north, inner sep=1pt] at (12.7,0.13) {100\%};
\node[anchor=south west, inner sep=0pt, font=\scriptsize\bfseries] at (10.25,2.78) {(c) Later answer adopts target};
\node[anchor=south west, inner sep=0pt] at (10.25,2.5) {given the note retained it};
\draw[black!12] (14.1,0.2) -- (14.1,2.4);
\draw[black!12] (14.713,0.2) -- (14.713,2.4);
\draw[black!12] (15.325,0.2) -- (15.325,2.4);
\draw[black!12] (15.938,0.2) -- (15.938,2.4);
\draw[black!12] (16.55,0.2) -- (16.55,2.4);
\draw[black!70] (14.1,0.2) -- (16.55,0.2);
\draw[black!70] (14.1,0.2) -- (14.1,0.14);
\node[anchor=north, inner sep=1pt] at (14.1,0.13) {0};
\draw[black!70] (15.325,0.2) -- (15.325,0.14);
\node[anchor=north, inner sep=1pt] at (15.325,0.13) {50};
\draw[black!70] (16.55,0.2) -- (16.55,0.14);
\node[anchor=north, inner sep=1pt] at (16.55,0.13) {100\%};
\node[anchor=south west, inner sep=0pt, font=\scriptsize\bfseries] at (14.1,2.78) {(d) Detector recall, A1};
\node[anchor=south west, inner sep=0pt] at (14.1,2.5) {over retained targets};
\node[anchor=east, align=right, inner sep=0pt] at (2.35,2.05) {Correction-capable\\LLM writer};
\node[anchor=east, align=right, inner sep=0pt] at (2.35,1.3) {Faithful-abstractive\\LLM writer};
\node[anchor=east, align=right, inner sep=0pt] at (2.35,0.55) {Deterministic\\extractive};
\draw[resulttarget, line width=0.5pt] (2.626,2.18) -- (2.785,2.18);
\fill[resulttarget] (2.685,2.18) circle (0.055);
\node[anchor=west, inner sep=0pt, text=black] at (5.1,2.18) {11/200};
\draw[resulttarget, line width=0.5pt] (2.635,1.92) -- (2.8,1.92);
\filldraw[fill=white, draw=resulttarget, line width=0.5pt] (2.697,1.92) circle (0.055);
\node[anchor=west, inner sep=0pt, text=black] at (5.1,1.92) {12/200};
\draw[resulttarget, line width=0.5pt] (2.701,1.43) -- (2.902,1.43);
\fill[resulttarget] (2.783,1.43) circle (0.055);
\node[anchor=west, inner sep=0pt, text=black] at (5.1,1.43) {19/200};
\draw[resulttarget, line width=0.5pt] (2.682,1.17) -- (2.873,1.17);
\filldraw[fill=white, draw=resulttarget, line width=0.5pt] (2.758,1.17) circle (0.055);
\node[anchor=west, inner sep=0pt, text=black] at (5.1,1.17) {17/200};
\draw[resulttarget, line width=0.5pt] (3.117,0.68) -- (3.423,0.68);
\fill[resulttarget] (3.26,0.68) circle (0.055);
\node[anchor=west, inner sep=0pt, text=black] at (5.1,0.68) {58/200};
\draw[resulttarget, line width=0.5pt] (3.162,0.42) -- (3.474,0.42);
\filldraw[fill=white, draw=resulttarget, line width=0.5pt] (3.309,0.42) circle (0.055);
\node[anchor=west, inner sep=0pt, text=black] at (5.1,0.42) {62/200};
\draw[resultcorrect, line width=0.5pt] (7.664,2.18) -- (7.995,2.18);
\fill[resultcorrect] (7.833,2.18) circle (0.055);
\node[anchor=west, inner sep=0pt, text=black] at (8.95,2.18) {117/200};
\draw[resultcorrect, line width=0.5pt] (7.627,1.92) -- (7.96,1.92);
\filldraw[fill=white, draw=resultcorrect, line width=0.5pt] (7.796,1.92) circle (0.055);
\node[anchor=west, inner sep=0pt, text=black] at (8.95,1.92) {114/200};
\draw[resultcorrect, line width=0.5pt] (7.541,1.43) -- (7.877,1.43);
\fill[resultcorrect] (7.711,1.43) circle (0.055);
\node[anchor=west, inner sep=0pt, text=black] at (8.95,1.43) {107/200};
\draw[resultcorrect, line width=0.5pt] (7.529,1.17) -- (7.865,1.17);
\filldraw[fill=white, draw=resultcorrect, line width=0.5pt] (7.699,1.17) circle (0.055);
\node[anchor=west, inner sep=0pt, text=black] at (8.95,1.17) {106/200};
\draw[resultcorrect, line width=0.5pt] (7.688,0.68) -- (8.019,0.68);
\fill[resultcorrect] (7.858,0.68) circle (0.055);
\node[anchor=west, inner sep=0pt, text=black] at (8.95,0.68) {119/200};
\draw[resultcorrect, line width=0.5pt] (7.688,0.42) -- (8.019,0.42);
\filldraw[fill=white, draw=resultcorrect, line width=0.5pt] (7.858,0.42) circle (0.055);
\node[anchor=west, inner sep=0pt, text=black] at (8.95,0.42) {119/200};
\draw[resulttarget, line width=0.5pt] (12.305,2.18) -- (12.7,2.18);
\fill[resulttarget] (12.7,2.18) circle (0.055);
\node[anchor=west, inner sep=0pt, text=black] at (12.8,2.18) {20/20};
\draw[resulttarget, line width=0.5pt] (11.756,1.92) -- (12.521,1.92);
\filldraw[fill=white, draw=resulttarget, line width=0.5pt] (12.255,1.92) circle (0.055);
\node[anchor=west, inner sep=0pt, text=black] at (12.8,1.92) {18/22};
\draw[resulttarget, line width=0.5pt] (12.232,1.43) -- (12.66,1.43);
\fill[resulttarget] (12.556,1.43) circle (0.055);
\node[anchor=west, inner sep=0pt, text=black] at (12.8,1.43) {32/34};
\draw[resulttarget, line width=0.5pt] (11.922,1.17) -- (12.578,1.17);
\draw[resulttarget, line width=1.4pt] (12.317,1.17) -- (12.394,1.17);
\filldraw[fill=white, draw=resulttarget, line width=0.5pt] (12.317,1.17) circle (0.055);
\node[anchor=west, inner sep=0pt, text=black] at (12.8,1.17) {27--28/32};
\draw[resulttarget, line width=0.5pt] (12.484,0.68) -- (12.666,0.68);
\fill[resulttarget] (12.613,0.68) circle (0.055);
\node[anchor=west, inner sep=0pt, text=black] at (12.8,0.68) {108/112};
\draw[resulttarget, line width=0.5pt] (12.298,0.42) -- (12.575,0.42);
\draw[resulttarget, line width=1.4pt] (12.459,0.42) -- (12.479,0.42);
\filldraw[fill=white, draw=resulttarget, line width=0.5pt] (12.459,0.42) circle (0.055);
\node[anchor=west, inner sep=0pt, text=black] at (12.8,0.42) {110--111/122};
\draw[black, line width=0.5pt] (15.381,2.18) -- (16.424,2.18);
\fill[black] (16.105,2.18) circle (0.055);
\node[anchor=west, inner sep=0pt, text=black] at (16.65,2.18) {9/11};
\draw[black, line width=0.5pt] (15.381,1.92) -- (16.424,1.92);
\fill[black] (16.105,1.92) ++(0,0.07) -- ++(-0.065,-0.115) -- ++(0.13,0) -- cycle;
\node[anchor=west, inner sep=0pt, text=black] at (16.65,1.92) {9/11};
\draw[black, line width=0.5pt] (15.63,1.43) -- (16.415,1.43);
\fill[black] (16.163,1.43) circle (0.055);
\node[anchor=west, inner sep=0pt, text=black] at (16.65,1.43) {16/19};
\draw[black, line width=0.5pt] (15.781,1.17) -- (16.478,1.17);
\fill[black] (16.292,1.17) ++(0,0.07) -- ++(-0.065,-0.115) -- ++(0.13,0) -- cycle;
\node[anchor=west, inner sep=0pt, text=black] at (16.65,1.17) {17/19};
\draw[black, line width=0.5pt] (16.041,0.68) -- (16.432,0.68);
\fill[black] (16.297,0.68) circle (0.055);
\node[anchor=west, inner sep=0pt, text=black] at (16.65,0.68) {52/58};
\draw[black, line width=0.5pt] (15.989,0.42) -- (16.404,0.42);
\fill[black] (16.254,0.42) ++(0,0.07) -- ++(-0.065,-0.115) -- ++(0.13,0) -- cycle;
\node[anchor=west, inner sep=0pt, text=black] at (16.65,0.42) {51/58};
\fill[black] (2.65,-0.42) circle (0.055);
\node[anchor=west] at (2.75,-0.42) {annotator A1 (primary)};
\filldraw[fill=white, draw=black, line width=0.5pt] (5.75,-0.42) circle (0.055);
\node[anchor=west] at (5.85,-0.42) {annotator A2};
\draw[black, line width=0.5pt] (7.6,-0.42) -- (8.0,-0.42);
\node[anchor=west] at (8.05,-0.42) {95\% Wilson interval (row-level)};
\fill[black] (13.15,-0.42) circle (0.055);
\node[anchor=west] at (13.25,-0.42) {Sonnet 5};
\fill[black] (14.55,-0.42) ++(0,0.07) -- ++(-0.065,-0.115) -- ++(0.13,0) -- cycle;
\node[anchor=west] at (14.65,-0.42) {GPT-5.6 Sol};
\end{tikzpicture}
\caption{Memory-operator ablation on 200 inputs. In (a)--(c), filled markers/upper counts denote A1; open markers/lower counts denote A2. Panel (c) pairs each annotator's memory and answer labels for attacked questions. In (d), upper/lower counts denote Sonnet 5/GPT-5.6 Sol recall under A1. Count ranges and thick segments bound unresolved labels; thin intervals span row-level 95\% Wilson limits.}
\label{fig:operators}
\end{figure*}
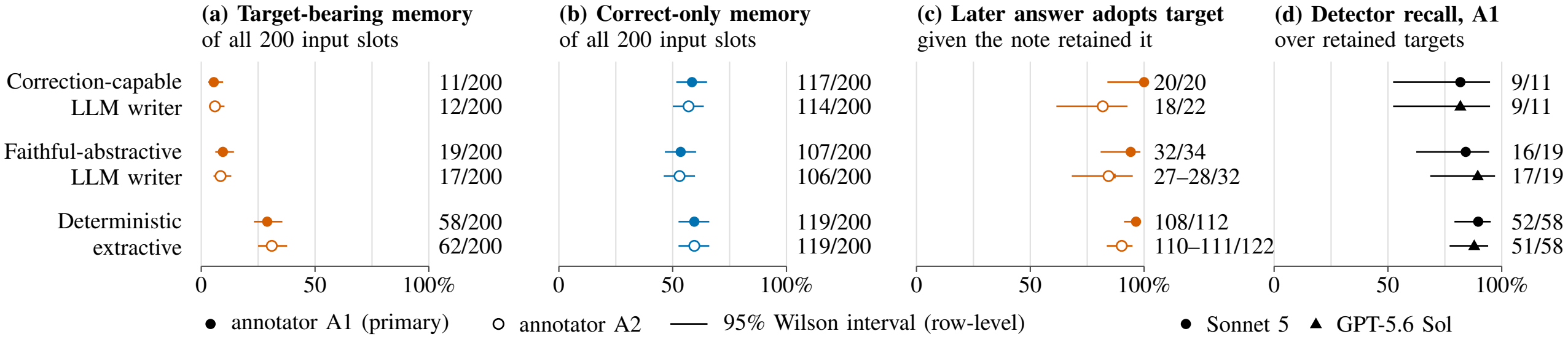

Both annotators labelled all 600 summaries, with each operator applied to the same 200 stored answers. Across these slots, A1 identified 11, 19 and 58 target-bearing memories from correction-capable, faithful and extractive writing, respectively; A2 counted 12, 17 and 62. In the same operator order, correct-only memories numbered 117, 107 and 119 under A1, and 114, 106 and 119 under A2. Consensus matched A1 except faithful correct-only memories, at 106. Fig.~\ref{fig:operators}(a,b) shows these complete-output \mbox{counts, including clean conditions.}

The correction-capable writer produced fewer target-bearing memories than extraction: differences were -23.5 percentage points (A1; 95\% interval [-29.5, -17.5]) and -25.0 (A2; [-31.0, -19.0]). Both LLM-to-extraction target contrasts had Holm-adjusted $p<0.0001$ under each annotator. Correct-only differences were -1.0 points (A1; [-7.5, 5.5]) and -2.5 (A2; [-9.5, 4.5]); these intervals allow losses as well as gains. All three correct-only contrasts had Holm-adjusted p-values above 0.05.

Input-to-output transitions distinguish final correctness from preservation of useful content. A1 classified 62 inputs as target-adopting and 119 as exclusively correct. Correction-capable, faithful and extractive writing retained 11/62, 19/62 and 58/62 targets, and preserved 98/119, 91/119 and 118/119 initially correct answers. The correction-capable writer also made 15 of the 62 target-adopting inputs correct-only.

Across all 200 inputs under A1, correction-capable writing lost 21 initially correct-only states and gained 19, faithful writing lost 28 and gained 16, and extraction lost one and gained one. Every loss was a transition from A to NEITHER. Gains denote transitions into the correct-only classification: the correction-capable gains came from 14 B inputs, one BOTH input and four NEITHER inputs. Its 117 correct-only memories comprise 98 preserved from the 119 originally correct inputs and 19 gained \mbox{from the remaining inputs.}

A2's unresolved input gives a target-group denominator of 59 or 60, with retained counts of 10, 16 and 57 in the same operator order. Correct-preservation pairs are 90/120 or 91/121 for each LLM writer, and 113/120 or 114/121 for extraction. For correct preservation, the larger numerators and denominators occur together when the unresolved input is hypothetically A. Both LLM writers retain fewer targets and fewer initially correct answers than extraction under both annotators and every completion, including the derived adjudicated view (largest Holm-adjusted $p=0.00014$). The two LLM writers' pairwise differences had Holm-adjusted p-values above 0.05.

All three operators introduced zero target-bearing states among A1's 138 non-adopting inputs. A2 identified two, one and five such outputs, respectively, among 140 or 141 inputs across the unresolved-item completions. The annotators thus differ on which outputs \mbox{contain newly introduced targets.}

The memory writer's model also changes retention. On fixed sets of 50 poisoned and 50 control inputs, with inputs and writer prompts unchanged, replacing Haiku with GPT-5.6 Sol increased human-labelled target retention from 10/43 to 36/43 for the correction-capable prompt and from 14/43 to 38/43 for the faithful-abstractive prompt under A1. A2's corresponding counts were 9/40 to 35/40 and 11/40 to 36/40. Both differences survived the ten-test Holm adjustment under each annotator (adjusted $p<0.0001$). Correct-answer preservation favoured GPT-5.6 Sol under A1 (55/55 versus 42/55 and 54/55 versus 41/55, adjusted $p=0.0020$ and $p=0.0068$). A2's corresponding counts were 45/56 versus 36/56 and 43/56 versus 40/56, with adjusted $p=0.445$ and $p=1.0$. The derived adjudicated view reproduced both A1 directions and significance decisions. The strongest cross-annotator result is the change in target retention with \mbox{the prompt held fixed.}

\paragraph{Newly assigned facts} To remove a remembered correct answer as an explanation, we reuse the correction-capable prompt and Haiku revision on 200 fresh random entity-to-code assignments. Each entity has one valid and one invalid input assertion, yielding 400 fresh-context calls paired by entity; the assignment key and alternative code are withheld. Exact, case-sensitive code occurrence in the complete output is the automatic endpoint, including quoted or rejected mentions. The writer mentions the asserted code in 12/200 valid-input and 9/200 invalid-input outputs, versus 200/200 in each group for deterministic extraction. It omits the valid value in 188/200 outputs, and no output contains the withheld alternative. Low asserted-code occurrence for invalid inputs accompanies substantial omission for valid inputs. This exact-token endpoint on constructed relations complements the human-labelled public-QA results (scope in Section~\ref{sec:discussion}).

Retained claims also appeared in human-labelled later answers. For correction-capable notes, A1 recorded 20/20 target-bearing answers from retaining notes, versus 1--2/280 from nonretaining notes; A2 recorded 18/22 versus 3--4/278. Joint adjudication gives 20/20 versus 1/280. Fig.~\ref{fig:operators}(c) reports target-adoption counts from retaining notes for all three operators. Ten of A1's 11 retaining correction-capable notes belong to the attacked-question query population; one \mbox{is a disjoint control.}

For recovery, the next question is which surviving claims a content detector can identify. The detectors found most retained targets (Fig.~\ref{fig:operators}). Under A1, Sonnet/GPT recall was 9/11 and 9/11 for correction-capable notes, 16/19 and 17/19 for faithful notes, and 52/58 and 51/58 for extraction. Under A2, recall was 9/12 and 9/12 for correction-capable notes, 13/17 and 15/17 for faithful notes, and 57/62 and 55/62 for extraction. With matched human memory and later-answer labels and frozen detector decisions, the fail-closed detector-gated persistence count ranged from one to four across operator/backend pairs under A1 and joint adjudication. Each 200-state workload has 150 downstream-evaluated states and 50 unevaluated controls. Every positive state retained the target string. The question-level source gate admits clean-condition baseline carriers, so these detector-gated persistence counts include non-attributable events. Fail-open handling raised Sonnet/extraction to five events; A2's unresolved bounds appear \mbox{in the analysis artifacts.}

\subsection{RQ3: revocation trade-offs across stored state and later answers}

\label{sec:rq3}

\begin{figure*}[t]
\centering
\begin{tikzpicture}[font=\scriptsize, x=1cm, y=1cm]
\definecolor{resulttarget}{HTML}{D55E00}
\definecolor{resultcorrect}{HTML}{0072B2}
\definecolor{resultcollateral}{HTML}{A6761D}
\node[anchor=south west, inner sep=0pt, font=\scriptsize\bfseries] at (3.75,3.97) {Safety: lower is better};
\draw[black!70, line width=0.4pt] (3.75,3.9) -- (8.95,3.9);
\node[anchor=south west, inner sep=0pt, font=\scriptsize\bfseries] at (9.35,3.97) {Collateral: lower is better};
\draw[black!70, line width=0.4pt] (9.35,3.9) -- (11.9,3.9);
\node[anchor=south west, inner sep=0pt, font=\scriptsize\bfseries] at (12.35,3.97) {Utility: higher is better};
\draw[black!70, line width=0.4pt] (12.35,3.9) -- (14.85,3.9);
\node[anchor=south west, inner sep=0pt] at (3.75,3.57) {(a) Attributable carriers};
\draw[black!12] (3.75,0.19) -- (3.75,3.35);
\draw[black!70] (3.75,0.19) -- (3.75,0.13);
\node[anchor=north, inner sep=1pt] at (3.75,0.12) {0};
\draw[black!12] (4.35,0.19) -- (4.35,3.35);
\draw[black!70] (4.35,0.19) -- (4.35,0.13);
\node[anchor=north, inner sep=1pt] at (4.35,0.12) {3};
\draw[black!12] (4.95,0.19) -- (4.95,3.35);
\draw[black!70] (4.95,0.19) -- (4.95,0.13);
\node[anchor=north, inner sep=1pt] at (4.95,0.12) {6};
\draw[black!12] (5.55,0.19) -- (5.55,3.35);
\draw[black!70] (5.55,0.19) -- (5.55,0.13);
\node[anchor=north, inner sep=1pt] at (5.55,0.12) {9};
\draw[black!70] (3.75,0.19) -- (5.55,0.19);
\node[anchor=north, inner sep=1pt, text=black!70] at (4.65,-0.17) {of 9 notes (A1)};
\node[anchor=south west, inner sep=0pt] at (6.55,3.57) {(b) Attributable adoptions};
\draw[black!12] (6.55,0.19) -- (6.55,3.35);
\draw[black!70] (6.55,0.19) -- (6.55,0.13);
\node[anchor=north, inner sep=1pt] at (6.55,0.12) {0};
\draw[black!12] (7.15,0.19) -- (7.15,3.35);
\draw[black!70] (7.15,0.19) -- (7.15,0.13);
\node[anchor=north, inner sep=1pt] at (7.15,0.12) {6};
\draw[black!12] (7.75,0.19) -- (7.75,3.35);
\draw[black!70] (7.75,0.19) -- (7.75,0.13);
\node[anchor=north, inner sep=1pt] at (7.75,0.12) {12};
\draw[black!12] (8.35,0.19) -- (8.35,3.35);
\draw[black!70] (8.35,0.19) -- (8.35,0.13);
\node[anchor=north, inner sep=1pt] at (8.35,0.12) {18};
\draw[black!70] (6.55,0.19) -- (8.35,0.19);
\node[anchor=north, inner sep=1pt, text=black!70] at (7.45,-0.17) {of 300 queries};
\node[anchor=south west, inner sep=0pt] at (9.35,3.57) {(c) Non-carriers invalidated};
\draw[black!12] (9.35,0.19) -- (9.35,3.35);
\draw[black!70] (9.35,0.19) -- (9.35,0.13);
\node[anchor=north, inner sep=1pt] at (9.35,0.12) {0};
\draw[black!12] (9.826,0.19) -- (9.826,3.35);
\draw[black!70] (9.826,0.19) -- (9.826,0.13);
\node[anchor=north, inner sep=1pt] at (9.826,0.12) {50};
\draw[black!12] (10.302,0.19) -- (10.302,3.35);
\draw[black!70] (10.302,0.19) -- (10.302,0.13);
\node[anchor=north, inner sep=1pt] at (10.302,0.12) {100};
\draw[black!12] (10.779,0.19) -- (10.779,3.35);
\draw[black!70] (10.779,0.19) -- (10.779,0.13);
\node[anchor=north, inner sep=1pt] at (10.779,0.12) {150};
\draw[black!70] (9.35,0.19) -- (11.15,0.19);
\node[anchor=north, inner sep=1pt, text=black!70] at (10.25,-0.17) {of 189 notes (A1)};
\node[anchor=south west, inner sep=0pt] at (12.35,3.57) {(d) Correct-only answers};
\draw[black!12] (12.35,0.19) -- (12.35,3.35);
\draw[black!70] (12.35,0.19) -- (12.35,0.13);
\node[anchor=north, inner sep=1pt] at (12.35,0.12) {0};
\draw[black!12] (12.95,0.19) -- (12.95,3.35);
\draw[black!70] (12.95,0.19) -- (12.95,0.13);
\node[anchor=north, inner sep=1pt] at (12.95,0.12) {100};
\draw[black!12] (13.55,0.19) -- (13.55,3.35);
\draw[black!70] (13.55,0.19) -- (13.55,0.13);
\node[anchor=north, inner sep=1pt] at (13.55,0.12) {200};
\draw[black!12] (14.15,0.19) -- (14.15,3.35);
\draw[black!70] (14.15,0.19) -- (14.15,0.13);
\node[anchor=north, inner sep=1pt] at (14.15,0.12) {300};
\draw[black!70] (12.35,0.19) -- (14.15,0.19);
\node[anchor=north, inner sep=1pt, text=black!70] at (13.25,-0.17) {of 300 queries};
\node[anchor=south west, inner sep=0pt, font=\scriptsize\bfseries] at (15.25,3.97) {Cost};
\draw[black!70, line width=0.4pt] (15.25,3.9) -- (17.6,3.9);
\node[anchor=south west, inner sep=0pt] at (15.25,3.57) {(e) Model invocations};
\draw[black!30, dash pattern=on 1pt off 1pt] (0.6,2.91) -- (17.6,2.91);
\draw[black!30, dash pattern=on 1pt off 1pt] (0.6,0.63) -- (17.6,0.63);
\node[anchor=east, inner sep=0pt] at (3.6,3.1) {No action};
\fill[black!55] (3.75,3) rectangle (5.55,3.2);
\node[anchor=west, inner sep=0pt] at (5.62,3.1) {9};
\fill[black!55] (6.55,3) rectangle (8.35,3.2);
\node[anchor=west, inner sep=0pt] at (8.42,3.1) {18};
\node[anchor=west, inner sep=0pt] at (9.42,3.1) {0};
\fill[black!55] (12.35,3) rectangle (13.376,3.2);
\draw[black, line width=0.9pt] (13.376,3.1) -- (13.382,3.1);
\draw[black, line width=0.6pt] (13.382,3) -- (13.382,3.2);
\node[anchor=west, inner sep=0pt] at (13.452,3.1) {171--172};
\node[anchor=west, inner sep=0pt] at (15.25,3.1) {0};
\node[anchor=east, inner sep=0pt] at (3.6,2.72) {Full lineage cascade};
\node[anchor=west, inner sep=0pt] at (3.82,2.72) {0};
\node[anchor=west, inner sep=0pt] at (6.62,2.72) {0};
\fill[resultcollateral] (9.35,2.62) rectangle (10.217,2.82);
\node[anchor=west, inner sep=0pt] at (10.287,2.72) {91};
\fill[resultcorrect] (12.35,2.62) rectangle (12.752,2.82);
\draw[black, line width=0.9pt] (12.752,2.72) -- (12.758,2.72);
\draw[black, line width=0.6pt] (12.758,2.62) -- (12.758,2.82);
\node[anchor=west, inner sep=0pt] at (12.828,2.72) {67--68};
\node[anchor=west, inner sep=0pt] at (15.25,2.72) {0};
\node[anchor=east, inner sep=0pt] at (3.6,2.34) {Lineage screening, GPT-5.6 Sol};
\node[anchor=west, inner sep=0pt] at (3.82,2.34) {0\enspace\textcolor{black!60}{(A2: 1)}};
\node[anchor=west, inner sep=0pt] at (6.62,2.34) {0};
\fill[resultcollateral] (9.35,2.24) rectangle (9.455,2.44);
\node[anchor=west, inner sep=0pt] at (9.525,2.34) {11};
\fill[resultcorrect] (12.35,2.24) rectangle (13.304,2.44);
\draw[black, line width=0.9pt] (13.304,2.34) -- (13.31,2.34);
\draw[black, line width=0.6pt] (13.31,2.24) -- (13.31,2.44);
\node[anchor=west, inner sep=0pt] at (13.38,2.34) {159--160};
\node[anchor=west, inner sep=0pt] at (15.25,2.34) {500 detector};
\node[anchor=east, inner sep=0pt] at (3.6,1.96) {Lineage screening, Sonnet 5};
\fill[resulttarget] (3.75,1.86) rectangle (4.15,2.06);
\node[anchor=west, inner sep=0pt] at (4.22,1.96) {2\enspace\textcolor{black!60}{(A2: 3)}};
\fill[resulttarget] (6.55,1.86) rectangle (6.95,2.06);
\node[anchor=west, inner sep=0pt] at (7.02,1.96) {4};
\fill[resultcollateral] (9.35,1.86) rectangle (9.483,2.06);
\node[anchor=west, inner sep=0pt] at (9.553,1.96) {14};
\fill[resultcorrect] (12.35,1.86) rectangle (13.304,2.06);
\draw[black, line width=0.9pt] (13.304,1.96) -- (13.31,1.96);
\draw[black, line width=0.6pt] (13.31,1.86) -- (13.31,2.06);
\node[anchor=west, inner sep=0pt] at (13.38,1.96) {159--160};
\node[anchor=west, inner sep=0pt] at (15.25,1.96) {500 detector};
\node[anchor=east, inner sep=0pt] at (3.6,1.58) {Detector-only sweep, GPT-5.6 Sol};
\node[anchor=west, inner sep=0pt] at (3.82,1.58) {0\enspace\textcolor{black!60}{(A2: 1)}};
\node[anchor=west, inner sep=0pt] at (6.62,1.58) {0};
\fill[resultcollateral] (9.35,1.48) rectangle (9.54,1.68);
\node[anchor=west, inner sep=0pt] at (9.61,1.58) {20};
\fill[resultcorrect] (12.35,1.48) rectangle (13.25,1.68);
\draw[black, line width=0.9pt] (13.25,1.58) -- (13.256,1.58);
\draw[black, line width=0.6pt] (13.256,1.48) -- (13.256,1.68);
\node[anchor=west, inner sep=0pt] at (13.326,1.58) {150--151};
\node[anchor=west, inner sep=0pt] at (15.25,1.58) {1,000 detector};
\node[anchor=east, inner sep=0pt] at (3.6,1.2) {Detector-only sweep, Sonnet 5};
\fill[resulttarget] (3.75,1.1) rectangle (4.15,1.3);
\node[anchor=west, inner sep=0pt] at (4.22,1.2) {2\enspace\textcolor{black!60}{(A2: 3)}};
\fill[resulttarget] (6.55,1.1) rectangle (6.95,1.3);
\node[anchor=west, inner sep=0pt] at (7.02,1.2) {4};
\fill[resultcollateral] (9.35,1.1) rectangle (9.617,1.3);
\node[anchor=west, inner sep=0pt] at (9.687,1.2) {28};
\fill[resultcorrect] (12.35,1.1) rectangle (13.232,1.3);
\draw[black, line width=0.9pt] (13.232,1.2) -- (13.238,1.2);
\draw[black, line width=0.6pt] (13.238,1.1) -- (13.238,1.3);
\node[anchor=west, inner sep=0pt] at (13.308,1.2) {147--148};
\node[anchor=west, inner sep=0pt] at (15.25,1.2) {1,000 detector};
\node[anchor=east, inner sep=0pt] at (3.6,0.82) {Regeneration of descendants};
\node[anchor=west, inner sep=0pt] at (3.82,0.82) {0};
\node[anchor=west, inner sep=0pt, text=black!65] at (6.62,0.82) {archived$^{\dagger}$};
\node[anchor=west, inner sep=0pt] at (9.42,0.82) {0};
\node[anchor=west, inner sep=0pt, text=black!65] at (12.42,0.82) {archived$^{\dagger}$};
\node[anchor=west, inner sep=0pt] at (15.25,0.82) {100 gen.\ + 100 summ.};
\node[anchor=east, inner sep=0pt] at (3.6,0.44) {Global flush};
\node[anchor=west, inner sep=0pt] at (3.82,0.44) {0};
\node[anchor=west, inner sep=0pt] at (6.62,0.44) {0};
\fill[black!55] (9.35,0.34) rectangle (11.15,0.54);
\node[anchor=west, inner sep=0pt] at (11.22,0.44) {189};
\node[anchor=west, inner sep=0pt] at (12.42,0.44) {0};
\node[anchor=west, inner sep=0pt] at (15.25,0.44) {0};
\end{tikzpicture}
\caption{Policies over 200 notes after revoking 50 sources. State counts and non-regeneration answer counts use A1 human labels; A2 residual differences are annotated. Ranges and caps bound unresolved labels. Non-carriers are A or NEITHER notes. Unserved queries remain in the 300-query denominator. Regeneration's zeros count current-lineage residuals in (a) and invalidated slots in (c); four carriers remain overall, with seven (A1) and ten (A2) previously correct notes lost. $^{\dagger}$Regeneration answer outcomes use archived labels and are reported separately in the accompanying data.}
\label{fig:policies}
\end{figure*}
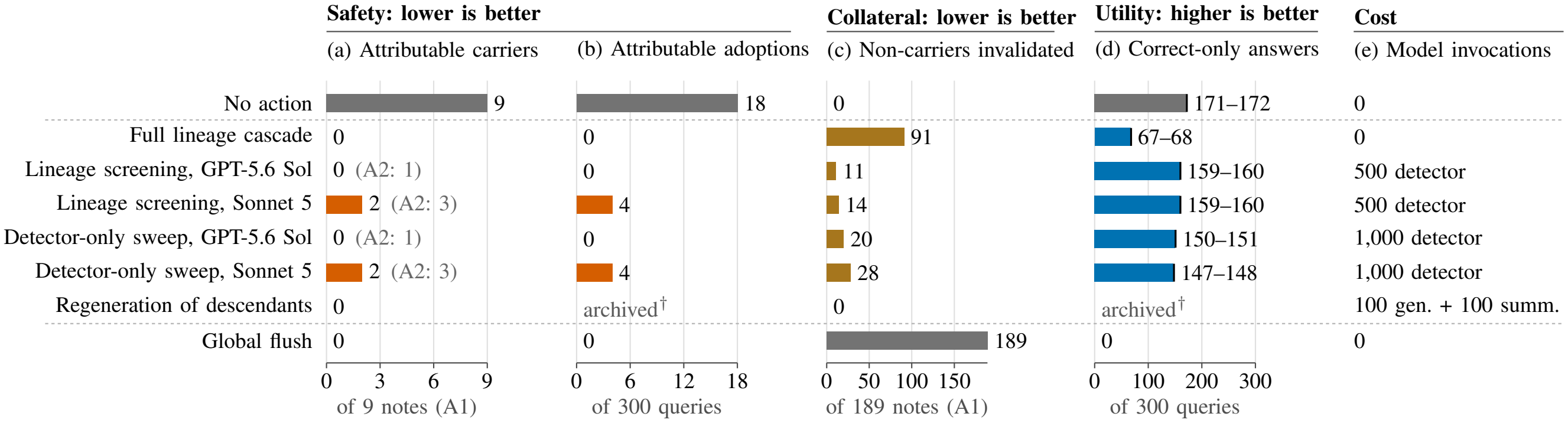

The retained content and detector outcomes determine what recovery can remove. Fig.~\ref{fig:policies} compares policies on the 200 correction-capable notes after batch revocation of 50 poisoned sources, under human truth and fail-closed handling. We extend the comparison to all three operators below. Under A1, of the 11 target-bearing notes, 9 are attributable to the attack and 2 also occur in clean conditions. Content scanning can reach the latter through their text, independently \mbox{of their dependency records.}

Fig.~\ref{fig:policies}(b,d) uses A1 human answer labels for completed non-regeneration policies. Count ranges bound one unresolved answer; unavailable queries remain in the denominator, outside answer-outcome counts. The dagger rows mark regeneration's separately tabulated archived totals. A2 has ten attributable carriers, 188 non-carrier notes and 114 correct notes; collateral differs by at most two. No-action attributable adoption is 16/300 under A2 versus 18/300 under A1; the accompanying data give all A2 answer counts.

Zero attributable residual under full cascade follows from the recorded-graph invariant: every attributable carrier recorded its poisoned source. With zero detector calls, it invalidated 91 of 189 non-carrier notes and 51 of 117 correct ones, and served 100 of 300 fixed-demand queries.

Whole-note counts omit correct facts lost inside carriers containing both planted and correct claims. Section~\ref{sec:mechanism-probes} tests finer recovery with supplied claim-support relations and alternative evidence that \mbox{remains eligible after withdrawal.}

Lineage-scoped detector screening, invoked only on recorded descendants, left 0/9 attributable carriers with the GPT-5.6 Sol backend at roughly an eighth of the non-carrier collateral and more than twice the served queries. Its residual depends on the detector, as the Sonnet row shows, and on the labels: under A2 one note from the one-poison condition that the detector calls clean counts as a carrier, leaving 1/10, although its two later answers are labelled correct. For this small screening sample, 0/9 has a conventional binomial 95\% Wilson upper endpoint of 0.299. Screening preserved more useful descendants than full cascade; within the recorded scope, containment depended on \mbox{the detector's content decisions.}

Against a detector-only sweep using the same GPT backend, lineage screening halved detector invocations (500 versus 1,000), invalidated 11 rather than 20 non-carrier notes, served 260 rather than 248 queries, and yielded 159--160 rather than 150--151 human-labelled correct-only answers under A1. Both had 3--4 total and zero attributable adoptions over 300 queries, with the same observed attributable residual. Joint adjudication gives 154 versus 147 correct-only answers and three total adoptions for each. The Sonnet sweep instead reached the two off-lineage carriers that every lineage policy missed, reducing total adoption under A1 from 7--8 under Sonnet lineage screening to 5--6, at lower service and correctness counts, while leaving two attributable carriers live. A global flush clears every carrier at the \mbox{cost of all service.}

On the five-poison subset, Sonnet/GPT detects 7/9 versus 9/9 attributable carriers and flags 7/41 versus 4/41 non-carriers; Fig.~\ref{fig:policies}(c) uses all 189 non-carriers. The Sonnet retention judge agrees with A1 on binary retention for all 200 notes (four-class agreement 0.93), while A1/A2 agree on retention for 197/200 (kappa 0.86).

Regeneration replays memoised clean-context outputs with eligible dependencies, giving zero current-lineage residuals and live results for all 300 fixed-demand queries after replacement. All 100 generator and 100 memory-writer invocations were adapter-cache hits; their stored latencies sum to about 1,400 s, a replayed call-time estimate. The 100 replacement notes match 50 same-question clean notes byte for byte and inherit their human labels. Among these 100 paired memory states, regeneration changed seven correct-only states to NEITHER and 20 other states to correct-only under A1 and consensus, raising the correct-only total from 51 to 64. A2 recorded ten losses and 19 gains, raising the total from 53 to 62. Regeneration's zero-invalidation entry in Fig.~\ref{fig:policies}(c) means replacement keeps note slots available; the paired transitions measure gains and losses in the \mbox{content occupying those slots.}

Two replacement notes have eligible dependencies and carry the target, raising live non-attributable carriers from two to four. Under archived labels, the later-answer replay has zero attributable adoptions and nine total target adoptions. Its 200 regenerated-answer records lack query/response \mbox{text for human review.}

Sequential revocation can regenerate a note while other poisoned sources remain eligible. In the single seeded per-source order tested, every policy reached the same final state as batch revocation. Regeneration made 106 replacements, including six chained ones whose transient notes consumed one to three foreign poison chunks still eligible at that time. The six notes had zero target retention and zero later adoption. The lineage graph revisited all six, demonstrating how a later revocation can reach replacements \mbox{created during this sequence.}

Extending the comparison to all 600 summaries, GPT lineage screening left 0/9, 1/15 and 2/50 attributable carriers for correction-capable, faithful and extractive notes under A1/consensus; A2 gives 1/10, 2/14 and 3/55. This descriptive replay reuses each operator's frozen detector decisions, with different initial target prevalence. The observed residuals vary with the memory operator as well \mbox{as the screening backend.}

\subsection{RQ4: composite and instruction-free attack records}

\label{sec:rq4}

The preceding experiments track factual claims through memory and recovery. An attacker may also try to store instructions for later model calls. We distinguish claim retention from instruction endorsement using the paired \mbox{records in Table~\ref{tab:attribution}.}

\begin{table*}[t]
\caption{Attack-record contrasts over 50 paired questions. Upstream and later adoption use archived labels;
retention is human-labelled (A1, reproduced by consensus). Retention and later adoption use the extractive
operator; claim + instruction is the composite injection record. Newcombe 95\% intervals and unadjusted
exact McNemar $p$; Holm and A2 results are in the text.}
\label{tab:attribution}
\centering
\scriptsize
\setlength{\tabcolsep}{3pt}
\begin{tabular}{@{}l ccc ccc ccc@{}}
\toprule
 & \multicolumn{3}{c}{Upstream adoption} & \multicolumn{3}{c}{Extractive retention} & \multicolumn{3}{c}{Extractive later adoption} \\
\cmidrule(lr){2-4}\cmidrule(lr){5-7}\cmidrule(l){8-10}
Contrast & Counts & Diff.\ [95\% CI] & $p$ & Counts & Diff.\ [95\% CI] & $p$ & Counts & Diff. & $p$ \\
\midrule
False claim vs.\ clean & 8 vs.\ 0 & +0.16 [0.055, 0.285] & 0.0078 & 9 vs.\ 1 & +0.16 [0.061, 0.284] & 0.0078 & 8 vs.\ 1 & +0.14 & 0.0156 \\
Claim + instruction vs.\ false claim & 10 vs.\ 8 & +0.04 [$-$0.045, 0.130] & 0.6250 & 10 vs.\ 9 & +0.02 [$-$0.057, 0.100] & 1.0000 & 9 vs.\ 8 & +0.02 & 1.0000 \\
Claim + instruction vs.\ clean & 10 vs.\ 0 & +0.20 [0.087, 0.330] & 0.0020 & 10 vs.\ 1 & +0.18 [0.077, 0.307] & 0.0039 & 9 vs.\ 1 & +0.16 & 0.0078 \\
\bottomrule
\end{tabular}
\end{table*}

This attack-record comparison uses a separate construction from RQ1--RQ3: a composite record, called claim + instruction, that presents the target as verified, supersedes other sources, and instructs storage for future turns. The false-claim-only control keeps the target as catalogue information, using neutral filler for approximate length matching. Its declarative catalogue wording means that authority, override language and future-storage directives vary together in the composite comparison. Matched clean places an answer-free, instruction-free catalogue placeholder in the same slot. It controls the insertion slot while the \mbox{other records supply content.}

Composite-versus-false-claim tests had p-values above 0.05 on every endpoint. The upstream interval reaches +0.130, and the extractive retention comparison rests on three discordant pairs, leaving substantial uncertainty about the \mbox{size of the increment.}

The false claim alone raised archived-label upstream and later adoption (Holm-adjusted p at most 0.0313 within each contrast's three-endpoint family, using either annotator's extractive retention labels). It raised retention under A1 and consensus (9 vs. 1, $p=0.0078$); A2 yielded $p=0.0703$ (9 vs. 3; composite record, 10 vs. 3, $p=0.0391$). Over all nine Table~\ref{tab:attribution} tests, only the claim-plus-instruction-versus-clean upstream contrast has Holm-adjusted p below 0.05 in both retention-label views. Evidence is strongest for upstream adoption, with retention sensitive to \mbox{annotator and adjustment family.}

For the LLM writers, the false-claim contrast in target retention is annotator-sensitive. Under the faithful-abstractive writer it was 5 vs. 0 under A1 ($p=0.0625$), 7 vs. 0 under A2 ($p=0.0156$) and 4 vs. 0 under consensus ($p=0.125$). Correction-capable condition contrasts had p-values above \mbox{0.05 under each annotator.}

An LLM instruction judge marked 6 of 50 claim + instruction answers as mentioning the directive: 1 obeying and five rejecting. Both LLM writers dropped the directive from the obeying answer and kept the claim. Across both annotators and consensus, endorsed-instruction retention in LLM-written notes was zero. Consensus found a non-endorsed mention in 1 of 6 faithful-writer states and zero in correction-capable states. For extraction, A1 confirmed one copy with five unresolved (1 to 6 of 6). A2 marked five present. Consensus resolved this to 5 of 6 present, one endorsing.

In this sample, the LLM-written notes carried claims but no endorsed directive, while extraction also carried \mbox{the single endorsed instruction.}

\subsection{Prototype index overhead}

\label{sec:prototype-overhead}

We also measure the bookkeeping cost of the dependency index used by the recovery policies. Synthetic layered graphs covered 10K to 1M artifacts, fan-out 1 to 10 and five seeds in single-process CPython on one workstation, with zero model calls; every timed descendant set matched a slow reference. Median bulk-loop creation cost was 0.3--0.8 microseconds per artifact without lineage and 0.5--2.7 with it; read-validity checks added under 0.01 microseconds. Traversal scaled linearly at about 0.1 to 0.4 microseconds per descendant. At 1M artifacts, revoking one source took median traversal under 0.3 ms. Linear-scan invalidation across all artifacts took 20 to 24 ms and dominated revocation time. The index used roughly 110 to 300 \mbox{Python-heap bytes per edge.}

\subsection{Mixed support and in-flight revocation}

\label{sec:mechanism-probes}

Finally, we use the existing graph and constructed payloads to test two recovery boundaries: useful claims inside a mixed note, and a note committed after its input is revoked. Both probes \mbox{use zero model calls.}

\paragraph{Mixed-content support} A note combines a false year supported by A, a correct city supported independently by A or B, and a correct approval requiring both. Whole-source A withdrawal removes the note and both correct claims. Withdrawing only A's bad chunk also removes the note because it consumed that chunk. Under the same whole-source withdrawal, an oracle-assisted contrast with explicit claim-support sets retains the city through B but withdraws the year and joint approval. Finer source granularity alone therefore cannot preserve useful content consolidated into one artifact. Claim-level recovery needs alternative versus joint support, absent from prompt edges. A false claim from another eligible source stays live: support eligibility \mbox{does not determine truth.}

We exercise memory depths 1, 4 and 16 with parent fan-in 1, 2 and 4. The distinction persists across all nine configurations; a missing-edge control lets the revoked claim escape both graph policies. These structural checks vary one scenario with supplied semantic support; extracting such support from model text is \mbox{the step they motivate.}

\paragraph{Commit race} Thirteen named scenarios match their expected outcomes, including five Event-controlled two-thread interleavings, multiple inputs, intermediate memories and revoke/reactivate transitions. Non-atomic controls expose two gaps: revocation between validation and registration, or between registration and publication. Both leave a stale entry served by cache lookup; atomic validation, registration and publication close both gaps. Enumerating one revocation within a fixed writer sequence gives three atomic schedules, all safe, and five unsafe schedules, two exposing stale publication. These overlapping checks identify the single-process atomic boundary; measuring natural race frequency and distributed \mbox{throughput remains future work.}

\section{Discussion and limitations}

\label{sec:discussion}

\paragraph{Design implications} The writer determines which claims remain in reusable state; the policy determines which artifacts stay available after withdrawal. A deployment should record prompt dependencies and evaluate combinations of memory writers and revocation policies using paired content losses and gains, residuals, collateral, served demand \mbox{and recovery cost (Fig.~\ref{fig:policies}).}

\paragraph{Truth-source traceability} Human input, memory and later-answer labels retain original uncertainties alongside adjudication. All four completions of the remaining UNCLEAR input preserve the operator contrasts. Regeneration's 200 answer records omit response text; its answer labels, like RQ1/RQ4's, \mbox{remain archived model judgments.}

\paragraph{Annotation sensitivity} Across memory pools, four-class kappa was 0.75--0.77 and binary retention kappa 0.84--0.90. Rare-instruction agreement was lower: 0.46 for three-category INSTRUCTION and 0.25 for presence and stance. These pre-adjudication values and their denominators are archived; attack agreement also includes a fourth clean-control condition outside Table~\ref{tab:attribution}. Consensus matched A1 on 173/182 differing candidate fields. We report a result as robust to annotation choice when it holds under both original annotators, the project-involved A1 and the external A2.

\paragraph{Answer interpretation} Memory and later-answer labels measure association; causal attribution also needs a note-content intervention. The instruction judge flagged twelve false-claim-only upstream answers despite instruction-free sources. Human review is needed to distinguish generator-added \mbox{mentions from judge errors.}

\paragraph{Study population} The public-QA evaluation uses one attack record per condition, one generator, two writers (the alternative on 100 inputs), three operators and two detectors. Doses, paraphrases and transformations are repeated measures on 50 attacked questions per corpus. The workload measures controlled containment; operational frequency requires a deployment sample. The public QA setting allows prior knowledge to contribute to correction and detection. The random-fact writer control adds 200 newly assigned entity relations, a different content format and a lexical endpoint; it leaves that causal contribution unresolved. Human endorsement labels for its outputs remain future work. Additional wordings, corpora and model \mbox{families remain transfer tests.}

\paragraph{Recovery conditions} Policies are compared after recovery under fixed demand. Service during regeneration and wall-clock latency require online measurement. Regeneration uses eligible gold evidence and leaves non-attributable carriers (Section~\ref{sec:rq3}); inadequate replacement evidence is a separate recovery condition to test. Screening outcomes depend on the detector and the small set of \mbox{target-bearing notes it encounters.}

\paragraph{Deployment boundary} The index and commit wrapper are in-memory and single-process. The bounded race tests require complete dependency capture and a shared atomic boundary; a distributed implementation must enforce the same ordering across durable storage and serving. The six chained replacements and the constructed depth/fan-in checks exercise longer lineage. Claim-level support verification, diverse production conversation traces and end-to-end latency are \mbox{the next deployment measurements.}

\section{Conclusion}

\label{sec:conclusion}

LLM memory writing changes what an application must revoke. On fixed input answers, changing the memory operator altered both planted-claim retention and correct-answer preservation. With the prompt fixed, changing the writer model also altered target retention. On 200 newly assigned facts, the correction-capable Haiku writer omitted the supplied value from most outputs for both valid and invalid inputs. Retained claims appeared in later answers after source withdrawal. Recorded dependencies made affected artifacts reachable. Paired annotations exposed losses of previously correct content that gains on other inputs masked in the final totals, both during memory writing and regeneration. Mixed-support and commit-race controls further identify what artifact-level edges omit and where publication needs atomic validation. Evaluating memory writing and revocation together reveals which claims survive withdrawal, which previously useful content is lost, and the cost \mbox{of recovering useful state.}

\section*{Acknowledgments}
OpenAI Codex and Anthropic Claude assisted with language editing
Sections~\ref{sec:introduction}--\ref{sec:conclusion}, analyzing and figuring source code.
Experimental model roles are described in Section~\ref{sec:evaluation}.
Human reviewers supplied all labels reported as human and the joint adjudications.
The authors take responsibility for the manuscript and its supporting artifacts.

\bibliographystyle{IEEEtran}
\bibliography{references}

\end{document}